\pdfoutput=1
\documentclass[11pt]{article}
\usepackage{eurosym}
\usepackage[margin=1in]{geometry}
\usepackage[T1]{fontenc}
\usepackage{lmodern}
\usepackage{microtype}
\usepackage{amsmath,amssymb}
\usepackage{graphicx}
\usepackage{booktabs}
\usepackage{xcolor}
\usepackage{tikz}
\usetikzlibrary{arrows.meta,positioning}
\usepackage{listings}
\usepackage[numbers,sort&compress]{natbib}
\usepackage[colorlinks=true,linkcolor=blue!50!black,citecolor=blue!50!black,urlcolor=blue!50!black]{hyperref}
\usepackage{caption}
\usepackage{float}
\title{\textbf{Lip Readers Are Good Teachers but Blind Critics:}\\[2pt] \large Lip-Reading-Supervised Latent Diffusion for a Photoreal Digital Human}
\author{Kaloyan Chernev\\ \small Aifnet\\ \small \texttt{kaloyan.chernev@aifnet.com}}
\date{December 2026}

\begin{document}
\maketitle

\begin{abstract}
We make the mouth of a photoreal game-engine character (a MetaHuman) readable by fine-tuning a latent-diffusion lip-sync model, LatentSync 1.6, with the loss of an automatic lip reader.
The lip reader scores a one-step estimate of the clean frames.
Alongside it are a regulariser towards the stock model, a temporal term and a mouth reconstruction term.
Two readers score the muted video: the optimisation reader (auto\_avsr) and a judge from another model family (AV-HuBERT).
Comparisons are paired per clip in reader likelihood, on test sets that are each read once and then retired.
On 60 Harvard sentences, written by others and unseen during development, the plain render has 75\%/78\% word error (auto\_avsr/AV-HuBERT), stock LatentSync 54\%/67\%, and the final system 22\%/32\%.
A control trained identically but without the lip-reading term reads 68\%/77\%, against 21\%/31\% with it.
The gain comes from the lip reader, not from adapting to the character.
The readers are good teachers but blind critics.
A person watching the outputs reported flicker, a twitch, a lack of expression and a smudged mouth interior.
At the size first noticed, calibrated versions of these defects move the readers by at most 0.03 nats, against a fine-tuning gain of over 1 nat, and blurring the plain render's mouth makes it more readable.
We trace the twitch to LatentSync's per-frame face alignment and fix it with temporal smoothing.
Seams, stutter and the mouth interior are fixed with temporal co-denoising, native-rate rendering and a reconstruction term on renders lit to show the teeth, with no net loss of readability.
The study covers one character, one voice and one non-blind viewer, with no human study.
We document the full protocol and recipe, which used \$73 of rented GPU time.
\end{abstract}

\section{Introduction}
TuringTest.dev measures how human an AI comes across, and its characters need a face.
A game-engine character (an Epic MetaHuman~\cite{epic2025metahuman}) is controllable and consistent from shot to shot, but its weak point is the mouth.
Audio-driven solvers produce plausible but, in our measurements, under-articulated lips (Section~\ref{sec:engine}).

We judge articulation by asking automatic lip readers to read the avatar's muted video, an idea used as a metric~\cite{vougioukas2020realistic,chen2020comprises,bigata2025keyface} and as supervision~\cite{wang2023talklip,filntisis2022spectre,danecek2023emote}.
We then fine-tune a pretrained latent-diffusion lip-sync model, LatentSync 1.6~\cite{li2024latentsync}, with one lip reader's loss and judge it with another.
This is differentiable-reward fine-tuning~\cite{clark2024draft,xu2023imagereward,prabhudesai2023alignprop} with a lip reader as the reward model.

The readers turned out to be good teachers.
They were also blind critics: a person looking at the videos found defects that neither reader registered.
Our contributions:
\begin{enumerate}
\item \textbf{A careful readability protocol for a synthetic face} (Section~\ref{sec:protocol}).
It uses an optimisation reader (auto\_avsr~\cite{ma2023autoavsr}) and a judge from a different model family (AV-HuBERT~\cite{shi2022avhubert}).
Comparisons are paired per clip, in nats, with confidence intervals.
Each test set is read once and then retired; test sets 1--4 were written in the project's own style, and test set 5 was written by others (Harvard sentences~\cite{harvard1969}).
TalkLip already evaluated with two readers~\cite{wang2023talklip}; what we add is the retire-after-one-read discipline and the paired statistics.
\item \textbf{Lip-reading supervision for one synthetic identity, with the control that isolates it} (Sections~\ref{sec:method}, \ref{sec:readability}).
We fine-tune on renders of an owned character with and without the lip-reading term, everything else equal.
On 60 unseen Harvard sentences, the run with the lip reader has 20.9\%/30.7\% word error (auto\_avsr/AV-HuBERT). The run without it has 67.8\%/77.4\%, close to the plain render's 74.8\%/78.2\%.
\item \textbf{A measured dissociation between the readers and what people see} (Section~\ref{sec:blind}).
We inject calibrated versions of the defects a human reported (alignment jitter, stutter, brightness pumping, a blurred mouth) and show how far reader scores move.
At the size a person first noticed, the defects move neither reader (at most 0.03 nats, against a fine-tuning gain of about 1 nat). Large jitter and a darkened mouth cost the judge about 0.12 nats. Blurring the plain render's mouth makes it \emph{more} readable to both.
\item \textbf{Fixes for those defects in LatentSync inference, each measured} (Section~\ref{sec:fixes}).
The fixes are temporal smoothing of the face alignment (the main cause of a visible twitch), temporal co-denoising of overlapping windows~\cite{wang2023genlvideo}, native-rate rendering, and a mouth reconstruction term trained on renders lit to show the teeth.
\item \textbf{A documented, costed recipe} (Section~\ref{sec:repro}, Appendix~\ref{app:recipe}): \$73.34 of rented GPU time in total.
\end{enumerate}

\begin{figure}[t]
\centering
\includegraphics[width=\linewidth]{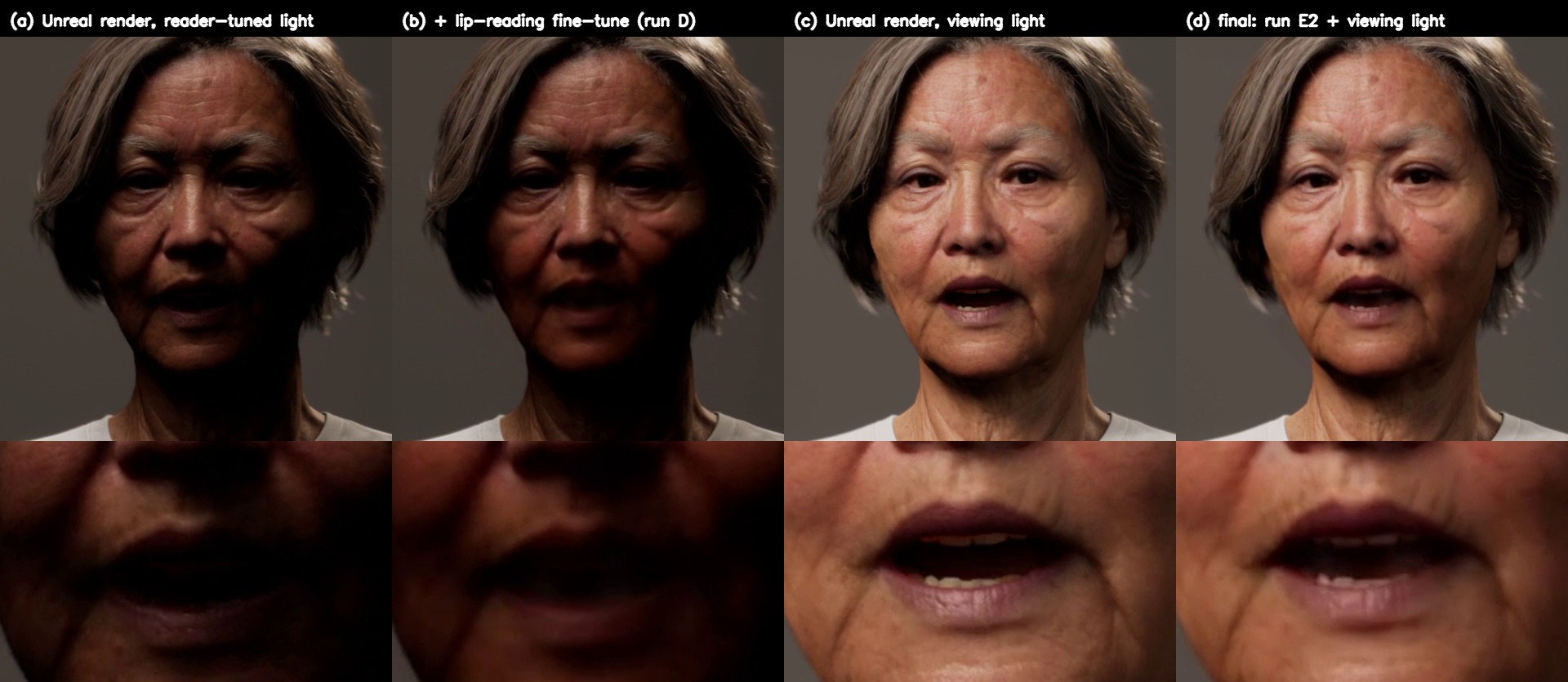}
\caption{One validation frame (line h9) at four stages, with mouth close-ups below.
(a)~Unreal render under the reader-preferred lighting (Section~\ref{sec:engine}): a key light 60$^\circ$ above the face and no fill.
(b)~After lip-reading fine-tuning (run D): very readable, but the mouth interior is a soft dark patch.
(c)~The render under \emph{presentation lighting} (fill restored, key lowered to 35$^\circ$), which shows the teeth.
(d)~The final system (run E2) on (c).
Panels (a,b) and (c,d) also differ in performance (Section~\ref{sec:fixes}); like-for-like comparisons are in Figure~\ref{fig:mouth} and Table~\ref{tab:quality}.
Tess is our own MetaHuman Creator character.}
\label{fig:teaser}
\end{figure}

\section{Related work}
\label{sec:related}

\paragraph{2D lip sync and talking heads.}
Mouth-inpainting lip sync began with Wav2Lip~\cite{prajwal2020wav2lip}, which uses a SyncNet expert~\cite{chung2016syncnet}.
Later systems include VideoReTalking~\cite{cheng2022videoretalking}, StyleSync~\cite{guan2023stylesync}, IP-LAP~\cite{zhong2023iplap} and DINet~\cite{zhang2023dinet}, and diffusion models such as DiffTalk~\cite{shen2023difftalk}, Diff2Lip~\cite{mukhopadhyay2023diff2lip}, MuseTalk~\cite{zhang2024musetalk}, LatentSync~\cite{li2024latentsync} and KeySync~\cite{bigata2025keysync}.
LatentSync's stage-2 training already supervises pixels through the one-step clean estimate $\hat{x}_0$, combining a SyncNet loss (weight 0.05), LPIPS~\cite{zhang2018lpips}, a reconstruction loss and TREPA, a temporal representation-alignment loss~\cite{li2024latentsync}.
Our fine-tune keeps that one-step pixel supervision and replaces SyncNet with a lip reader, as TalkLip did for a GAN~\cite{wang2023talklip}.
Single-image portrait animation (SadTalker~\cite{zhang2023sadtalker}, VASA-1~\cite{xu2024vasa}, EMO~\cite{tian2024emo}) and Gaussian head avatars~\cite{qian2023gaussianavatars} are alternatives to an engine character with a neural mouth pass; we do not compare against them.

\paragraph{3D speech-driven animation.}
Rig-based and learned systems map speech to face motion; examples are JALI~\cite{edwards2016jali}, VOCA~\cite{cudeiro2019voca}, FaceFormer~\cite{fan2022faceformer}, CodeTalker~\cite{xing2023codetalker} and Audio2Face-3D~\cite{nvidia2025a2f}.
SPECTRE~\cite{filntisis2022spectre} and EMOTE~\cite{danecek2023emote} train 3D faces with lip-reading perceptual losses; EMOTE needed a motion prior to stop that loss causing artifacts, which parallels our temporal term.
Our engine-side study (Section~\ref{sec:engine}) tunes MetaHuman's audio solver~\cite{epic2025metahuman} with render and lighting levers instead.

\paragraph{Lip reading as metric and as supervision.}
Lip-reading WER has been used to score talking faces~\cite{vougioukas2020realistic,chen2020comprises}.
KeyFace introduced LipScore~\cite{bigata2025keyface}, and AV-HuBERT-based experts have been used both to train and to evaluate~\cite{yaman2024avhubertexpert}.
TalkLip trains with an AV-HuBERT expert and evaluates with two readers~\cite{wang2023talklip}.
Our readers are auto\_avsr~\cite{ma2023autoavsr,autoavsrcode}, whose crop recipe comes from~\cite{ma2022vsrml}, and AV-HuBERT Large~\cite{shi2022avhubert,avhubertcode}.
Both are trained on LRS3~\cite{afouras2018lrs3}, and AV-HuBERT's pre-training adds VoxCeleb2~\cite{chung2018voxceleb2}; LRS2~\cite{chung2017lrs,afouras2018deep} is the other standard benchmark.
LLM-decoder readers such as VSP-LLM~\cite{yeo2024vspllm} would be a less related third reader.
Visemes and homophenes, words that look alike on the lips, bound what any reader can do~\cite{fisher1968visemes}.

\paragraph{Reward fine-tuning and over-optimisation.}
Backpropagating a differentiable reward through a diffusion model's output~\cite{clark2024draft,prabhudesai2023alignprop,xu2023imagereward}, or optimising it with RL and a KL penalty~\cite{fan2023dpok,black2023ddpo}, risks over-optimising the reward model~\cite{gao2023overopt}.
Our ``blind critic'' finding is a perceptual instance of that gap.
Our regulariser plays the role of the KL penalty.

\paragraph{Temporal consistency.}
Overlapping windows denoised jointly appear in Gen-L-Video (temporal co-denoising)~\cite{wang2023genlvideo}, in FreeNoise~\cite{qiu2024freenoise}, and spatially in MultiDiffusion~\cite{bartal2023multidiffusion}.
Motion modules~\cite{guo2024animatediff} give within-window coherence.
Smoothing face detections over time is standard practice; the One Euro filter~\cite{casiez2012oneeuro} is the usual causal choice.
Flow-compensated warping error~\cite{lai2018blind} measures temporal consistency without counting real motion.

\paragraph{Perception of virtual humans.}
Render style changes how virtual humans are perceived~\cite{mcdonnell2012renderme}, and seeing the face improves speech intelligibility in noise~\cite{sumby1954visual}.
We run no human study; Appendix~\ref{app:study} gives the one we propose.

\section{Evaluation protocol}
\label{sec:protocol}

\paragraph{Avatar, voice and rendering.}
The engine-side study (Section~\ref{sec:engine}) used a licensed MetaHuman bought on Fab; it is not shown, and its renders never went through a generative model (only the two lip readers read them).
All neural work uses \emph{Tess}, our own MetaHuman Creator character built from Epic's ``Grace'' preset.
For licensees who accept it, Epic's EULA update 22 (2026-10-30, announced the day before) deletes the restrictions on using MetaHuman characters to train or test AI and on using Unreal Engine as a training input to generative AI; MetaHuman Creator is licensed under that EULA, while assets bought on Fab keep their sellers' AI terms~\cite{epic2026eula,epic2026eulalog}.
Lines are voiced by ElevenLabs v3 ``Jessica''~\cite{elevenlabs}.
Each is padded with 0.6\,s before and 1\,s after, normalised to $-16$~LUFS and stored as 48\,kHz mono.
Face curves come from MetaHuman's Audio Driven Animation solver~\cite{epic2025metahuman} (its internal class name, Speech2Face, is unrelated to Oh et al.).
A script then:
\begin{itemize}
\item closes the mouth in silences;
\item places f/v lip--teeth contact from wav2vec\,2.0 alignment~\cite{baevski2020wav2vec2};
\item scales brows, eyes and articulation;
\item adds blinks and glances;
\item drives the neck from the solver's head curves.
\end{itemize}
Rendering uses Movie Render Queue at 1920$\times$1080 with 4 spatial anti-aliasing samples per pixel (Table~\ref{tab:render}).

\paragraph{Splits.}
Table~\ref{tab:splits} lists every split.
Lines in the project's style were written by an AI writing assistant under the author's direction, all in the same style; the fine-tuning lines (f) are disjoint from every evaluation line.
Test set 5 consists of Harvard sentences~\cite{harvard1969}.
They were written by others, are phonetically balanced, short (7.7 words on average) and hard to predict.

\begin{table}[t]
\centering\small
\resizebox{\linewidth}{!}{%
\begin{tabular}{@{}lllll@{}}
\toprule
Name & Lines & Role & Words/line & Read on test (systems) \\
\midrule
tuning & s1--s20 & engine-side rounds optimise on these & 15.7 & -- \\
selection & s21--s40 & engine-side tuning; neural checkpoint choice & 15.7 & -- \\
fine-tuning & f1--f226 & neural training (f217--f226: loss validation) & 14.5 & -- \\
validation (dev) & h1--h10, t1--t8, u1--u12 & finalists compared here & 15.0 & -- \\
test 1 & t1--t8 & read once 2026-11-03, now dev & 14.4 & v00, v14 \\
test 2 & u1--u12 & read once 2026-11-04, now dev & 14.7 & v14, v39 \\
test 3 & x1--x12 & read once 2026-11-06, now dev & 15.1 & plain, stock, run B, run D \\
test 4 & y1--y12 & read once 2026-11-07, now dev & 13.1 & plain, run D, run E2 \\
test 5 & z1--z60 & Harvard sentences, read once 2026-11-08 & 7.7 & 8 (Table~\ref{tab:main}) \\
\bottomrule
\end{tabular}}
\caption{Data splits. The validation numbers in this paper use the 30 lines h, t and u; the retired sets x and y are reported separately.}
\label{tab:splits}
\end{table}

\paragraph{Readers and statistics.}
auto\_avsr (checkpoint \texttt{vsr\_trlrs2lrs3vox2avsp\_base}, 20.3\% WER on LRS3) is the optimisation reader.
AV-HuBERT Large (\texttt{self\_large\_vox\_433h}, 26.9\% on LRS3) is the judge.
The judge never enters a loss, but it \emph{was} consulted when choosing guidance, runs and checkpoints, so validation numbers are selection-biased for both readers.
Both read video only.
The primary statistic is the reader's teacher-forced negative log-likelihood (NLL) of the script, in nats per token, averaged over five crop offsets.
Variants are compared paired on the same clips: $\Delta$NLL with a 95\% $t$-interval, and counts of clips better or worse by more than 0.08 nats.
WER is the mean of per-clip WERs with 95\% bootstrap intervals over clips.

Re-rendering an unchanged variant moves a clip by 0.06--0.10 nats (standard deviation per clip, maximum 0.21) and its WER by 10--18 points.
Short-clip WER is therefore noisy, and conclusions rest on paired NLL.
The two readers' NLLs use different tokenisers and are compared by sign, not size.
Raw WER is primary.
A spelling and number normaliser (\texttt{wer\_norm.py}) was written \emph{after} test set 4 was read; it is applied to every system alike, and reported alongside raw WER.

\paragraph{Calibration.}
On three 10-second clips of a real speaker (a public-domain recorded address, used for measurement only), auto\_avsr reads 0--7\% and AV-HuBERT 0--26\% WER on the native video.
The speaker is a public figure who may be in the readers' training data.
The text and domain differ from ours, so this is a loose anchor, not a ceiling.
We also redrew these clips with stock LatentSync, using the speaker's own audio, as a reconstruction test (Section~\ref{sec:ethics}).

\section{Method}
\label{sec:method}

\begin{figure}[t]
\centering
\begin{tikzpicture}[node distance=4mm and 2.6mm, every node/.style={font=\scriptsize, align=center},
  box/.style={draw, rounded corners=2pt, minimum height=10mm, text width=18mm, fill=blue!4},
  nbox/.style={box, fill=orange!8}, rbox/.style={draw, dashed, rounded corners=2pt, text width=34mm, minimum height=8mm},
  >={Stealth[length=2mm]}]
\node[box] (txt) {line of text};
\node[box, right=of txt] (tts) {TTS voice\\(ElevenLabs)};
\node[box, right=of tts] (s2f) {audio solver\\+ perform.py};
\node[box, right=of s2f] (ue) {UE 5.8 render\\25\,fps, 4 spp};
\node[nbox, right=of ue] (al) {smoothed\\face alignment};
\node[nbox, right=of al] (ls) {fine-tuned\\LatentSync 1.6};
\node[box, below=9mm of ls] (out) {final video};
\node[rbox, left=22mm of out] (rd) {auto\_avsr: training reward\\AV-HuBERT: judge only};
\draw[->] (txt) -- (tts); \draw[->] (tts) -- (s2f); \draw[->] (s2f) -- (ue); \draw[->] (ue) -- (al); \draw[->] (al) -- (ls);
\draw[->] (ls) -- (out); \draw[->, dashed] (out) -- node[below]{silent video} (rd);
\draw[->] (tts.south) |- ++(0,-4mm) -| node[pos=0.25, below]{audio (Whisper features)} ([xshift=-5mm]ls.south);
\end{tikzpicture}
\caption{Pipeline. Engine stages (blue) render the character speaking; neural stages (orange) redraw the lower face from the audio, using the render itself as reference.}
\label{fig:pipeline}
\end{figure}
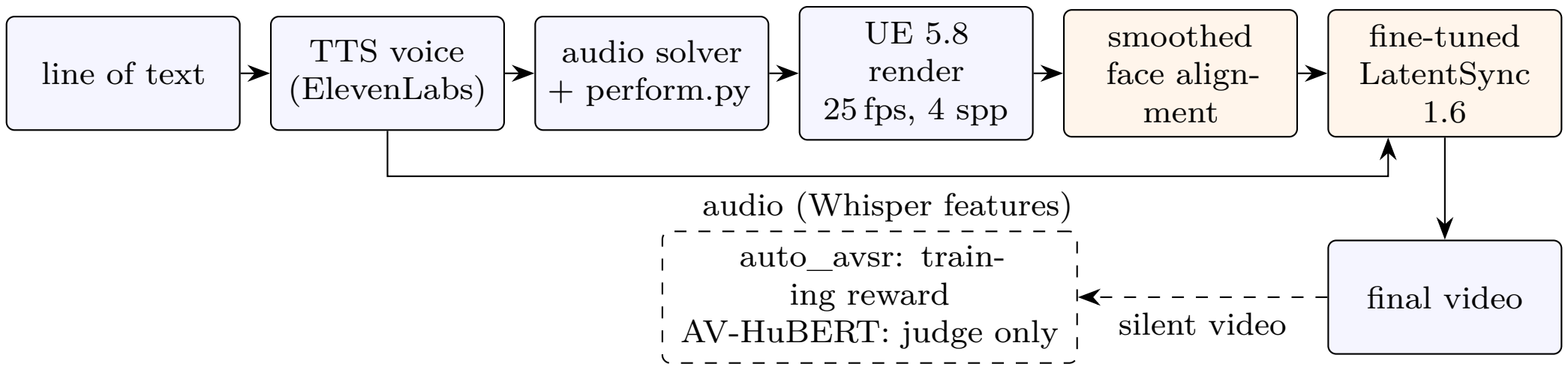

Figure~\ref{fig:pipeline} shows the pipeline.

\subsection{Fine-tuning objective}
We fine-tune LatentSync 1.6's UNet (attention and motion-module weights: 675\,M of 1{,}267\,M parameters).
The data is renders of the f-lines, prepared exactly as inference prepares them:
\begin{itemize}
\item InsightFace landmarks~\cite{insightface} and an affine-aligned $512^2$ face; the detector is SCRFD~\cite{guo2022scrfd};
\item Whisper-tiny audio features~\cite{radford2022whisper};
\item LatentSync's fixed lower-face mask.
\end{itemize}

\paragraph{The reference is the target.}
LatentSync conditions on the masked frame and on reference frames.
At inference both come from the render, so the model sees the render's own mouth.
We train the same way (reference latents = target latents), whereas LatentSync's own training draws the reference from a distant segment.
The model is therefore a \emph{mouth editor conditioned on the render} rather than a pure audio-to-mouth generator.
Its behaviour on renders with wrong or closed mouths is untested.

\paragraph{Training step.}
Each step takes $K{=}3$ consecutive 16-frame windows of one clip, with a timestep $t\sim\mathcal{U}[0,1000)$ per window and LatentSync's mixed noise.
It forms $\hat{x}_0=(x_t-\sqrt{1-\bar\alpha_t}\,\epsilon_\theta)/\sqrt{\bar\alpha_t}$, decodes the lower 320 rows with the VAE, and pastes them into the frame as inference does, giving $g$; $r$ is the render.
With $\tau$ indexing frames:
\begin{equation}
\mathcal{L}=\lambda_\text{lip}\,\mathcal{L}_\text{VSR}\big(\mathrm{crop}(g)\big)
+\lambda_\text{reg}\,\mathrm{mean}\big(\epsilon_\theta-\epsilon_{\theta_0}\big)^2
+\lambda_\text{temp}\,\mathcal{L}_\text{temp}
+\lambda_\text{rec}\,\mathcal{L}_\text{rec}.
\label{eq:loss}
\end{equation}
\begin{itemize}
\item \textbf{Lip-reading term.} $\mathcal{L}_\text{VSR}$ is auto\_avsr's teacher-forced loss (0.1\,CTC + 0.9\,attention) on the words inside the window.
The 96-pixel mouth patch is cropped differentiably with per-frame affines that reproduce the reader's crop recipe.
The affines are fitted on the \emph{render's} landmarks, so the crop does not follow the generated mouth.
The crop is augmented (scale 0.95--1.05, rotation $\pm3^\circ$, shift $\pm2$\,px, random 88-pixel crop, flip, brightness).
\item \textbf{Regulariser.} $\theta_0$ is always \emph{stock} LatentSync, also for runs initialised from earlier fine-tunes.
\item \textbf{Temporal term.} $\mathcal{L}_\text{temp}=\mathrm{mean}\,\mathrm{relu}(|\Delta_\tau^2 g|-|\Delta_\tau^2 r|)$, applied for $t<500$. It penalises frame-to-frame acceleration beyond the render's own. Unlike TREPA it works in pixels, and it also penalises articulation larger than the render's.
\item \textbf{Reconstruction term.} $\mathcal{L}_\text{rec}=\lVert m_g-m_r\rVert_1+\mathrm{LPIPS}_\text{alex}(m_g,m_r)$ on a 128-pixel colour mouth crop $m$ (0.8$\times$ the reader's patch), for $t<600$, on every fourth frame.
\end{itemize}
We use AdamW with learning rate $10^{-5}$ (constant, no weight decay), fp16 autocast with gradient scaling, gradient-norm clipping at 1.0, and seed 1247.
Clipping is active on 39\% (run D) to 55\% (run E2) of steps, so the effective balance between terms is not set by the $\lambda$s alone.
Table~\ref{tab:runs} lists the runs; we write ``X@$n$'' for run X at step $n$.

\begin{table}[t]
\centering\small
\begin{tabular}{@{}llllllll@{}}
\toprule
Run & init & data & steps & $\lambda_\text{lip}$ & $\lambda_\text{reg}$ & $\lambda_\text{temp}$ & $\lambda_\text{rec}$ \\
\midrule
pilot & stock & s1--s5 (val.\ s6) & 300 & 0.05 & 1 & -- & -- \\
A & stock & f1--f100 (val.\ f101--f110) & 750$^\dagger$ & 0.05 & 1 & -- & -- \\
B & stock & f1--f216 & 2000 & 0.05 & 1 & -- & -- \\
C / D & B@2000 & f1--f216 & 750 & 0.05 & 3 & 1 / 5 & -- \\
E1 / E2 & D@500 & f1--f216, new renders$^\ddagger$ & 1000 & 0.05 & 3 & 5 & 0.2 / 0.6 \\
\midrule
S1 (control pair) & stock & new renders$^\ddagger$ & 1000 & 0.05 & 3 & 5 & 0.6 \\
S0 (no lip reader) & stock & new renders$^\ddagger$ & 1000 & \textbf{0} & 3 & 5 & 0.6 \\
NR (no rec.) & D@500 & new renders$^\ddagger$ & 500 & 0.05 & 3 & 5 & \textbf{0} \\
\bottomrule
\end{tabular}
\caption{Fine-tuning runs; loss-validation lines f217--f226 unless stated.
$^\dagger$A GPU fault at step 999; checkpoints to 750 survived.
$^\ddagger$Re-rendered f-lines under presentation lighting with the expressive performance at native 25\,fps, prepared with smoothed alignment (Section~\ref{sec:fixes}).
For S1, S0 and NR the evaluated checkpoint was fixed in advance as the last step.
A100: about 7.5\,s/step; H100: about 6.6\,s/step.}
\label{tab:runs}
\end{table}

\subsection{Inference}
We use 20 DDIM steps~\cite{song2021ddim}.
At guidance 1.0 classifier-free guidance~\cite{ho2022cfg} is effectively off, because the pipeline enables it only above 1.0.
Two inference changes (Section~\ref{sec:fixes}):
\begin{itemize}
\item \textbf{Temporal co-denoising.} 16-frame windows at stride 8 predict noise jointly at every step; predictions are averaged per frame with linear ramps, and one scheduler step updates the whole clip~\cite{wang2023genlvideo}.
\item \textbf{Smoothed alignment.} The three alignment points (brow centres and nose) are detected on every frame, smoothed with a Gaussian ($\sigma{=}2$ frames, non-causal) and then used to warp.
\end{itemize}

\section{Readability}
\label{sec:readability}

\paragraph{Off the shelf.}
On Tess (40 tuning lines), stock LatentSync at its defaults (guidance 1.5, DeepCache~\cite{ma2024deepcache}) lowered auto\_avsr WER from 51\% to 34\% ($\Delta$NLL $-0.23\pm0.17$).
AV-HuBERT did not move: $-0.08\pm0.13$, noise.
Guidance 3.0 and 1.0 were both worse.
KeySync (run in fp16 with 12 steps to fit our GPU, which may handicap it) lost to LatentSync on both readers.

\paragraph{Fine-tuning.}
\begin{itemize}
\item \textbf{Pilot.} A 300-step pilot on five lines took the selection lines from 36\%/55\% (stock; auto\_avsr/AV-HuBERT) to 18\%/20\%; the judge improved on 18 of 20 clips.
\item \textbf{Run A} read 3.5\%/10.0\% on validation (29 clips better and 0 worse for auto\_avsr, 30 better for AV-HuBERT).
Words that never occur in the f-lines improved as much as the rest (AV-HuBERT recall 0.42$\to$0.82).
\item \textbf{Runs B and D} (Section~\ref{sec:fixes}) read about 2--4\%/7--10\% on validation.
\end{itemize}
Table~\ref{tab:main} gives every test-set read.

\paragraph{Is it the lip reader?}
All of these runs also adapt the model to Tess's renders.
The control pair S1/S0 (Table~\ref{tab:runs}) differs only in $\lambda_\text{lip}$.
Without the lip reader, S0 stays near the plain render; with it, S1 matches the final system.
On validation, S0 (no lip reader) reads 39.6\%/57.4\% and S1 4.2\%/11.6\% (auto\_avsr/AV-HuBERT; plain render 55.5\%/62.2\%); S1 vs S0 $\Delta$NLL $-0.798$ [$-0.956$, $-0.640$] and $-0.747$ [$-0.877$, $-0.617$]. On test set 5, S0 reads 67.8\%/77.4\% and S1 20.9\%/30.7\% ($\Delta$NLL $-1.265$ [$-1.422$, $-1.108$] and $-1.194$ [$-1.338$, $-1.050$]).
Adapting to the character alone buys little: S0 improves on the plain render by $-0.32$ nats for auto\_avsr on test set 5, and by an insignificant $-0.07$ for AV-HuBERT.
The lip-reading term buys nearly all of the gain.
S1 also shows that the B$\to$D$\to$E lineage is unnecessary.
Starting from stock weights, 1000 steps on the final renders read within noise of E2 on test set 5: E2 vs S1 $-0.047$ [$-0.102$, $+0.009$] and $-0.007$ [$-0.064$, $+0.050$].
The judge never enters the loss, and its WER falls by 47 points (77.4\%$\to$30.7\%).
That argues against a gain specific to the optimisation reader, though both readers share LRS3-family training data (Section~\ref{sec:ethics}).

\begin{table}[t]
\centering\small
\resizebox{\linewidth}{!}{%
\begin{tabular}{@{}llcccc@{}}
\toprule
Test set (lines) & System & auto\_avsr WER [95\% CI] & AV-HuBERT WER [95\% CI] & $\Delta$NLL vs plain (auto / AV-H) & better/worse \\
\midrule
3 (x, 12) & plain render (reader-tuned light) & 60.4 [47.8, 73.2] & 50.5 [37.1, 63.5] & -- & -- \\
 & stock LatentSync & 39.3 [28.5, 49.5] & 53.8 [37.9, 69.6] & $-0.30$ / $-0.19$ & 6/5, 8/4 \\
 & run B & 1.6 [0.0, 3.3] & 6.1 [3.3, 9.0] & $-1.22$ / $-0.86$ & 12/0, 12/0 \\
 & run D (guidance 1.0) & 2.7 [0.0, 6.2] & 7.1 [3.8, 10.5] & $-1.22$ / $-0.77$ & 12/0, 12/0 \\
\midrule
4 (y, 12) & plain render (presentation light) & 65.4 [50.1, 80.3] & 69.2 [53.1, 84.6] & -- & -- \\
 & run D & 17.0 [10.7, 24.0] & 21.2 [13.9, 28.7] & $-1.22$ / $-0.95$ & 12/0, 12/0 \\
 & \textbf{final: run E2} & 17.5 [7.6, 29.8] & 25.2 [14.6, 36.6] & $-1.29$ / $-0.96$ & 12/0, 12/0 \\
\midrule
5 (z, 60) & plain render (presentation light) & 74.8 [69.0, 80.7] & 78.2 [70.6, 86.3] & -- & -- \\
 & plain render (reader-tuned light) & 76.8 [70.3, 83.3] & 80.9 [74.9, 86.7] & $-0.13$ / $-0.08$ & 33/22, 31/20 \\
 & stock LatentSync & 53.9 [46.8, 61.1] & 67.0 [59.3, 74.7] & $-0.71$ / $-0.48$ & 52/8, 47/9 \\
 & run D & 22.2 [17.1, 27.4] & 33.5 [27.8, 39.4] & $-1.59$ / $-1.25$ & 60/0, 57/3 \\
 & \textbf{final: run E2} & 22.1 [16.7, 27.5] & 31.9 [26.4, 37.4] & $-1.64$ / $-1.27$ & 60/0, 58/1 \\
 & S1 (control, with lip reader) & 20.9 [16.1, 25.9] & 30.7 [25.1, 36.4] & $-1.59$ / $-1.26$ & 60/0, 58/0 \\
 & S0 (control, no lip reader) & 67.8 [60.5, 74.8] & 77.4 [72.2, 82.4] & $-0.32$ / $-0.07$ & 36/15, 28/24 \\
 & NR (no reconstruction term) & 19.6 [14.6, 24.8] & 31.9 [26.4, 37.7] & $-1.68$ / $-1.25$ & 60/0, 58/2 \\
\bottomrule
\end{tabular}}
\caption{Every system read on each Tess test set, each read once (raw WER, mean over clips; bootstrap CIs over lines; $\Delta$NLL paired with 95\% $t$-intervals).
On test sets 3 and 4 the plain render uses the reader-tuned and the presentation lighting respectively.
Test set 5 shows both.}
\label{tab:main}
\end{table}

\paragraph{Line difficulty, not a generalisation gap.}
The drop from 2--8\% WER on validation to 15--25\% on test set 4 could suggest a generalisation gap: a fine-tune adapted to its training text.
The data do not support that (Table~\ref{tab:gap}).
In NLL, the primary statistic, every system loses about 0.3 nats from validation to test set 4, the plain render included.
The difference-in-differences between fine-tune and plain render is about zero, with an interval spanning zero.
The y-lines are simply harder for the readers' decoders: they are shorter, giving less language context, and contain visually ambiguous spans.
WER exaggerates the change near the floor, because it is nonlinear in NLL.
Lexical distance does not explain it either: set u is further from the f-lines than set y and reads at 2--10\%.
Test set 5 points the same way, more strongly.
Every system reads worse on the Harvard sentences, but the plain render loses the most.
From validation to test set 5 it loses $+0.82$/$+0.71$ nats (auto\_avsr/AV-HuBERT), against $+0.40$/$+0.41$ for E2 and $+0.45$/$+0.43$ for run D.
The fine-tune's advantage therefore grows on other writers' text.
The difference-in-differences, E2 vs plain, is $-0.42$ [$-0.70$, $-0.15$] for auto\_avsr and $-0.30$ [$-0.53$, $-0.07$] for AV-HuBERT (bootstrap).
These lines are half as long as ours (7.7 words), which removes most of the language context the decoders use.
In WER the final system has 22.1\%/31.9\%; the goal of under 20\% is met on validation but not on these harder lines.

\begin{table}[t]
\centering\small
\resizebox{\linewidth}{!}{%
\begin{tabular}{@{}lcccc@{}}
\toprule
& \multicolumn{2}{c}{auto\_avsr NLL} & \multicolumn{2}{c}{AV-HuBERT NLL}\\
System & dev $\to$ test 4 & shift & dev $\to$ test 4 & shift \\
\midrule
Plain render (presentation light) & 1.41 $\to$ 1.75 & +0.34 & 1.21 $\to$ 1.48 & +0.27 \\
Run D & 0.19 $\to$ 0.52 & +0.34 & 0.24 $\to$ 0.53 & +0.29 \\
Run E2 (final) & 0.19 $\to$ 0.46 & +0.28 & 0.24 $\to$ 0.52 & +0.28 \\
\midrule
\multicolumn{5}{@{}l}{Difference-in-differences, E2 vs plain: auto\_avsr $-0.07$ [$-0.49$, $+0.38$]; AV-HuBERT $+0.00$ [$-0.29$, $+0.31$] (bootstrap).}\\
\bottomrule
\end{tabular}}
\caption{Validation (30 lines) vs test set 4 (12 lines) in reader NLL. On test set 4 every system loses about the same; on test set 5 the plain render loses about twice as much as the fine-tunes (text).}
\label{tab:gap}
\end{table}

\paragraph{Is the readability real?}
A reader can be fooled by patterns that do not survive mild degradation.
We re-read the final system and the plain render after downscaling by 0.5, JPEG at quality 30, and a Gaussian low-pass ($\sigma{=}2$\,px) (Table~\ref{tab:blind}, lower half).
The final system's gain survives. The three probes cost it at most 0.017 nats (auto\_avsr) and 0.011 (AV-HuBERT), under 2\% of its gain over the plain render on the same clips. Its readability is therefore not carried by fine, high-frequency patterns that degrade easily. Low-pass filtering \emph{helps} the plain render ($-0.11$/$-0.06$), which fits the readers' preference for a soft mouth.
One sign of reward hacking is visible in training.
$\mathcal{L}_\text{VSR}$ is lowest on the \emph{noisiest} timesteps, where $\hat{x}_0$ is a blurry average (run D: 0.52 for $t\ge750$ against 0.72 for $t<250$).
That matches the readers' preference for a soft, dark mouth (Section~\ref{sec:blind}).
Restricting the lip loss to low $t$, as ReFL does~\cite{xu2023imagereward}, is untested.

\section{What the lip readers do not see}
\label{sec:blind}

After the first fine-tunes, the project owner, who was not blind to condition, reported a sequence of defects.
The first report: \emph{``Lips work is amazing\ldots{} The issue though is that there are some artifacts and flickering on the mouth.''}
Later reports covered a twitch, a lack of expression, and a mouth interior that was a ``smudge blob''.

\paragraph{Dissociation, measured.}
To test whether the readers are indifferent to such defects, we injected calibrated versions of each into the final system's 30 validation clips, and into the plain render's, and re-read them (\texttt{perturb.py}).
The defects are:
\begin{itemize}
\item lower-face translation jitter, drawn independently per frame with $\sigma$ = 1 and 3\,px (at $\sigma{=}1$\,px its jerk, the mean $|\Delta^2_\tau|$ per coordinate, is about 2\,px, the size of the alignment jerk we later measured);
\item a 5\,Hz stutter, freezing every fifth frame;
\item lower-face brightness pumping of $\pm6\%$;
\item a mouth blurred with $\sigma{=}3$\,px;
\item a mouth darkened to 60\%.
\end{itemize}
Table~\ref{tab:blind} gives the result.
The readers are not blind to every defect, but their sensitivity is badly matched to a viewer's.
\begin{itemize}
\item \textbf{Small defects.} At $\sigma{=}1$\,px, about the size of the alignment jerk the owner saw as a twitch (Section~\ref{sec:fixes}), jitter does not move either reader on the final system: $+0.025$ [$-0.004$, $+0.053$] and $+0.001$ [$-0.019$, $+0.020$] nats. On the same clips the fine-tune gains $-1.22$ and $-0.96$ nats over the plain render. A blurred mouth, the ``smudge'' that prompted the reconstruction term, costs at most 0.02 nats.
\item \textbf{Large defects.} These do register. Jitter at $\sigma{=}3$\,px and a darkened mouth cost AV-HuBERT about 0.12 nats, and brightness pumping costs both readers about 0.07. Each is still under 13\% of the fine-tuning gain.
\item \textbf{The wrong sign.} On the plain render, blur and low-pass filtering make the video \emph{more} readable for both readers. Jitter improves AV-HuBERT's read.
\end{itemize}
Used as a reward, a reader would therefore not penalise, and might reward, the softening a person objects to.
This is what we mean by ``blind critics''.
Sensitivity is not zero, but it is far too small, and sometimes of the wrong sign, for a reader to stand in for a viewer.
Our evidence for what a person notices is one non-blind viewer.
Measuring human detection thresholds for the same perturbations needs a study (Appendix~\ref{app:study}).

\begin{table}[t]
\centering\small
\resizebox{\linewidth}{!}{%
\begin{tabular}{@{}lcccc@{}}
\toprule
Perturbation (30 validation clips) & \multicolumn{2}{c}{final system: $\Delta$NLL} & \multicolumn{2}{c}{plain render: $\Delta$NLL}\\
& auto\_avsr & AV-HuBERT & auto\_avsr & AV-HuBERT \\
\midrule
lower-face jitter, $\sigma{=}1$\,px & $+0.02$ [$-0.00$, $+0.05$] & $+0.00$ [$-0.02$, $+0.02$] & $-0.03$ [$-0.11$, $+0.04$] & $-0.08$ [$-0.14$, $-0.01$] \\
lower-face jitter, $\sigma{=}3$\,px & $+0.04$ [$+0.00$, $+0.08$] & $+0.12$ [$+0.07$, $+0.17$] & $+0.03$ [$-0.10$, $+0.15$] & $-0.13$ [$-0.24$, $-0.01$] \\
5\,Hz stutter (frame freeze) & $+0.03$ [$+0.00$, $+0.06$] & $+0.03$ [$+0.00$, $+0.05$] & $+0.03$ [$-0.04$, $+0.11$] & $-0.01$ [$-0.10$, $+0.08$] \\
brightness pumping, $\pm6\%$ & $+0.08$ [$+0.02$, $+0.13$] & $+0.07$ [$+0.03$, $+0.11$] & $+0.17$ [$+0.04$, $+0.30$] & $-0.07$ [$-0.17$, $+0.03$] \\
mouth blur, $\sigma{=}3$\,px & $+0.02$ [$-0.00$, $+0.04$] & $+0.01$ [$-0.00$, $+0.02$] & $-0.12$ [$-0.20$, $-0.04$] & $-0.09$ [$-0.14$, $-0.05$] \\
mouth darkened to 60\% & $+0.07$ [$+0.03$, $+0.11$] & $+0.11$ [$+0.07$, $+0.16$] & $+0.01$ [$-0.13$, $+0.15$] & $+0.12$ [$+0.01$, $+0.22$] \\
\midrule
downscale $\times0.5$ & $+0.02$ [$-0.01$, $+0.04$] & $+0.01$ [$-0.00$, $+0.02$] & $-0.04$ [$-0.09$, $+0.01$] & $-0.02$ [$-0.04$, $+0.01$] \\
JPEG quality 30 & $+0.01$ [$-0.00$, $+0.03$] & $+0.01$ [$-0.00$, $+0.03$] & $+0.01$ [$-0.06$, $+0.08$] & $+0.02$ [$-0.02$, $+0.05$] \\
low-pass $\sigma{=}2$\,px & $+0.01$ [$-0.01$, $+0.04$] & $+0.00$ [$-0.01$, $+0.01$] & $-0.11$ [$-0.17$, $-0.05$] & $-0.06$ [$-0.10$, $-0.03$] \\
\bottomrule
\end{tabular}}
\caption{Reader response to calibrated defects (paired against the unperturbed video; 95\% $t$-intervals).
Upper half: defects of the kind a human reported.
Lower half: robustness probes.}
\label{tab:blind}
\end{table}

\section{Finding and fixing the defects}
\label{sec:fixes}

Table~\ref{tab:fixes} lists the reported defects with their measurement, cause and fix.
Table~\ref{tab:judge} shows what each fix cost the judge.

\paragraph{Flicker.}
\textbf{Metric.} \texttt{flicker.py} computes the mean $|f_{\tau+1}-2f_\tau+f_{\tau-1}|$ (8-bit grey levels) over a fixed $360\times220$ mouth crop.
It counts real motion and render noise as well, so it is only a diagnostic, comparable only under the same lighting and performance.
Table~\ref{tab:quality} adds a flow-compensated warping error, which removes real motion.

\textbf{Fixes and effect.} Under reader-tuned lighting, run B scored 3.72 against the render's 2.05.
The temporal term (run D) brought it to 2.58, with no measurable change in readability.
Guidance 1.0 brought it to 2.32.
Pasting only a feathered lip region onto the render traded readability for smoothness.

\begin{figure}[t]
\centering
\includegraphics[width=0.82\linewidth]{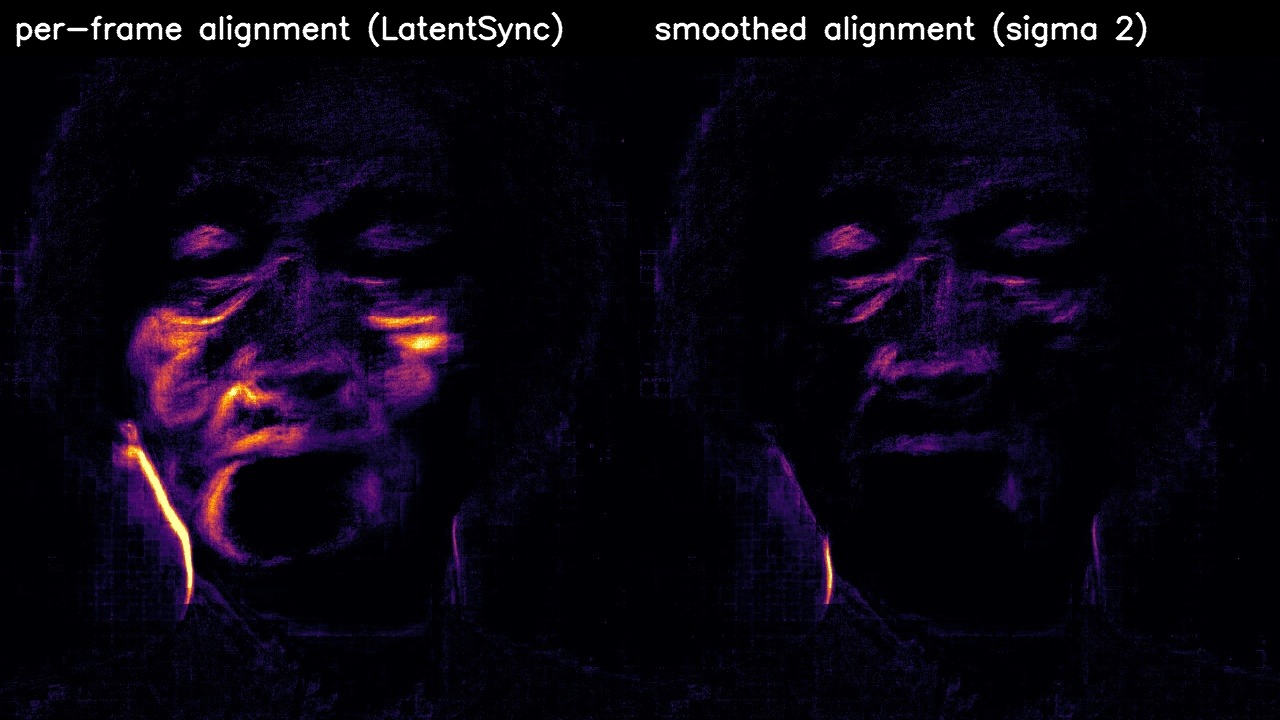}
\caption{Per-pixel temporal jerk of the AI output minus that of the plain render (three validation clips under reader-tuned lighting; brighter means more excess; negative values clipped to black).
Left: LatentSync's per-frame alignment; the cheeks, the nasolabial folds and the jaw outline shake.
Right: smoothed alignment ($\sigma{=}2$ frames); the large excess is gone, and a residual remains along the jaw edge, under the eyes and on the folds.}
\label{fig:jerk}
\end{figure}

\paragraph{Twitch.}
A half-speed side-by-side placed the twitch in the AI output only, on the jaw, chin and cheek wrinkles.
There were three mechanical causes:
\begin{enumerate}
\item \textbf{Frame-rate conversion.} 30\,fps renders were converted to 25\,fps by dropping frames.
Landmark speed by output phase (mod 5) peaked at 1.22 on the frame after each drop, a peak-to-trough ratio of 1.35 against 1.10 for the 30\,fps source.
Rendering natively at 25\,fps gave 1.12.
\item \textbf{Chunk seams.} The first two frames of each 16-frame chunk moved 17--22\% more than average.
Temporal co-denoising reduced flicker on chunk-start frames from 2.77 to 2.12 (measured together with a motion-interpolated 25\,fps input), at about twice the inference cost.
\item \textbf{Per-frame alignment, the main cause.}
LatentSync's detector already rounds the 106 landmarks to whole pixels; LatentSync then rounds the three averaged alignment points again, and its only smoothing is a one-step 0.8/0.2 filter on a bias term.
The points jerk by 1.9--2.5\,px per frame (mean $|\Delta^2_\tau|$ per coordinate, 27 validation clips), and the redrawn face is pasted back through the same transform.
Smoothing the points over time ($\sigma{=}2$ frames) and dropping the second rounding cut this to 0.15--0.23\,px.
Most of the gain comes from the smoothing.
Mouth flicker fell from 2.08 to 1.50, below the plain render's 1.91 (Figure~\ref{fig:jerk}), with readability unchanged for both readers (Table~\ref{tab:judge}).
\end{enumerate}

\paragraph{Expression.}
Measured with Face Mesh~\cite{kartynnik2019facemesh} against the real speaker, Tess's motion range was smaller: head translation 3--6$\times$, brows 2.3$\times$ and cheeks 2.2$\times$.
The lip-reading rounds had calmed brows and eyes.
We raised the brow gain to 1.0 (from 0.6) and the head-rotation gain to 2.0 (2.35$\times$ the default 0.85), and added cheek raise 0.3 and body sway 0.5.
Head translation range rose 2.1$\times$ and brow range 1.4$\times$.
More range is not more natural, and the real reference is one formal speaker over longer clips.
This change cost the judge $+0.046$ nats (Table~\ref{tab:judge}).

\begin{figure}[t]
\centering
\includegraphics[width=\linewidth]{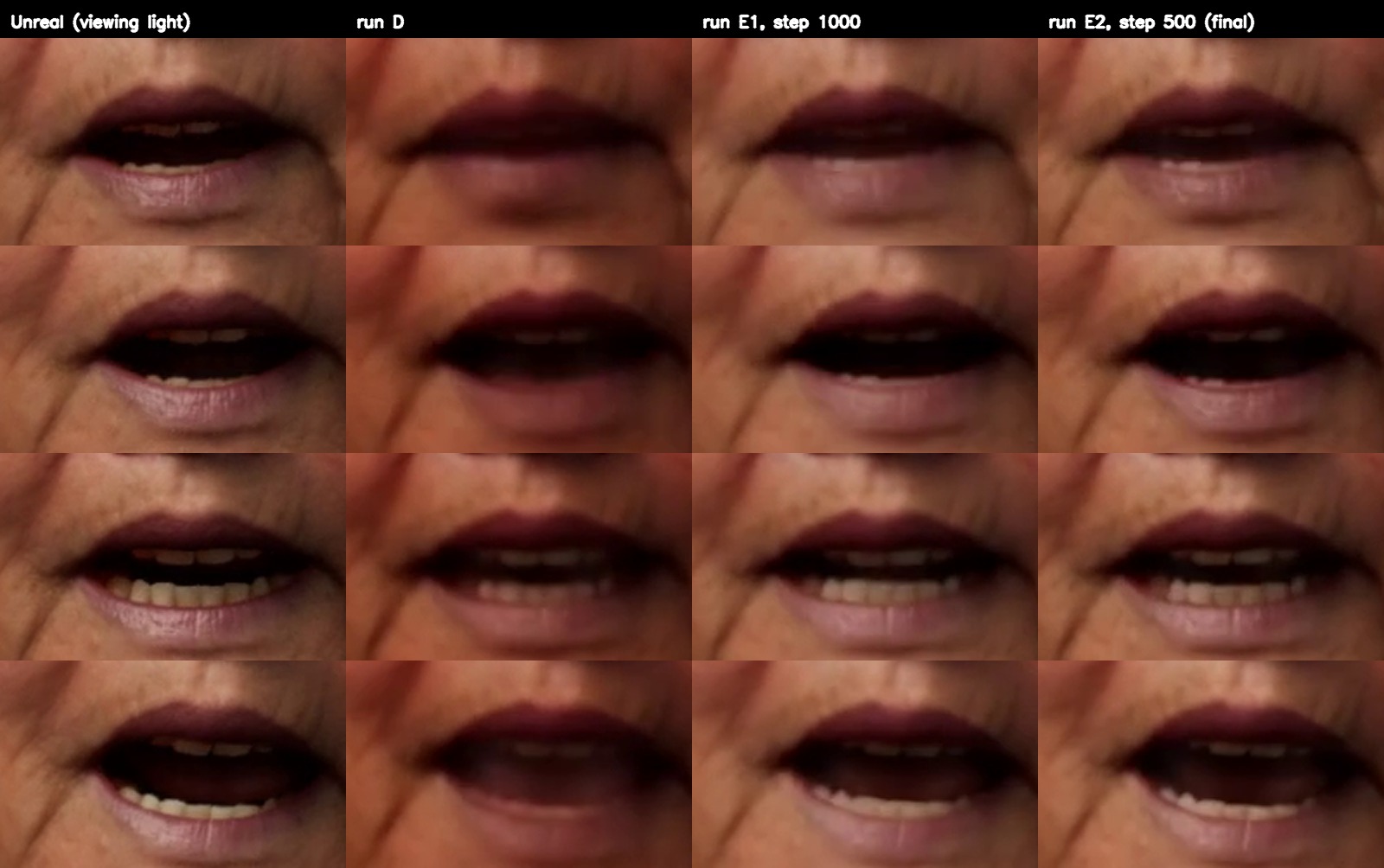}
\caption{Open-mouth frames from four selection lines (s27, s31, s36, s39) under presentation lighting, the frame per line chosen as the darkest mouth in the render.
The selection lines were also used to choose E2@500, so this figure is not independent evidence.
Run D paints a dark, soft interior over teeth that the render shows.
E1 and E2 draw teeth in rows 3--4; in rows 1--2 the upper teeth are faint.
No condition shows the tongue.
The crops are $200\times120$ pixels of the 1080p frame, upscaled.}
\label{fig:mouth}
\end{figure}

\paragraph{Mouth interior.}
The reader-preferred lighting leaves the mouth interior black in the render itself (Section~\ref{sec:engine}), and runs A--D had no reconstruction term.
We therefore \emph{reversed} the engine-side lighting finding for the final system.
Presentation lighting (fill 0.6, key 4.5 at 35$^\circ$, Table~\ref{tab:render}) shows the teeth in the render; run D on it still painted a dark interior (Figure~\ref{fig:mouth}).
Runs E1/E2 add $\mathcal{L}_\text{rec}$ and train on re-rendered f-lines.
We chose E2@500 on the selection lines from six candidates (E1 and E2 at steps 500, 750 and 1000).
All six read within noise of run D there; E2@500 read 3.0\%/7.6\% against D's 6.4\%/10.3\% and, by inspection, had the crispest teeth.
Two things changed at once in E: the training renders and the reconstruction term.
Run NR (run D on the new renders without $\mathcal{L}_\text{rec}$) separates them.
NR reads like E2 on test set 5 ($\Delta$NLL, NR vs E2: $-0.046$ [$-0.110$, $+0.018$] and $+0.019$ [$-0.046$, $+0.084$]).
So the reconstruction term buys no readability; what it buys is image quality (Table~\ref{tab:quality}).
\begin{itemize}
\item \textbf{New renders (D$\to$NR).} Lower-face colour shift drops from $\Delta E$ 5.91 to 3.41, detail rises from 0.42 to 0.48, and warp excess falls from 0.30 to 0.26.
\item \textbf{Reconstruction term (NR$\to$E2).} Colour shift drops further to 2.84, detail rises to 0.55, warp excess falls to 0.22, and identity similarity rises from 0.977 to 0.987.
\end{itemize}
We did not inspect NR's teeth side by side with E2's.

\begin{table}[t]
\centering\small
\resizebox{\linewidth}{!}{%
\begin{tabular}{@{}lcccc@{}}
\toprule
Change (30 validation clips, paired) & auto\_avsr $\Delta$NLL & AV-HuBERT $\Delta$NLL & AV-HuBERT WER \\
\midrule
overlap windows (+ interpolated 25\,fps input) & $+0.032$ [$-0.015$, $+0.080$] & $+0.046$ [$+0.007$, $+0.085$] & 10.4$\to$12.5\% \\
native 25\,fps + overlap & $+0.034$ [$-0.011$, $+0.078$] & $+0.050$ [$+0.005$, $+0.094$] & 10.4$\to$13.5\% \\
smoothed alignment & $-0.025$ [$-0.051$, $+0.001$] & $-0.003$ [$-0.024$, $+0.019$] & 13.5$\to$11.7\% \\
expressive performance & $+0.004$ [$-0.023$, $+0.032$] & $+0.046$ [$+0.012$, $+0.081$] & 11.7$\to$17.5\% \\
presentation lighting & $-0.024$ [$-0.069$, $+0.022$] & $-0.100$ [$-0.145$, $-0.055$] & 17.5$\to$8.0\% \\
run E2 (rec.\ term, new renders) & $-0.002$ [$-0.045$, $+0.042$] & $+0.003$ [$-0.041$, $+0.046$] & 8.0$\to$8.1\% \\
\midrule
cumulative (run D stack $\to$ final) & $-0.012$ [$-0.074$, $+0.049$] & $-0.004$ [$-0.046$, $+0.038$] & 10.4$\to$8.1\% \\
\bottomrule
\end{tabular}}
\caption{What each fix cost the readers. Three changes each cost the judge about 0.05 nats; presentation lighting recovered it, so the net change is zero.}
\label{tab:judge}
\end{table}

\begin{table}[t]
\centering\small
\resizebox{\linewidth}{!}{%
\begin{tabular}{@{}lllll@{}}
\toprule
Reported defect & Measurement & Cause & Fix & Effect \\
\midrule
flicker & mouth $|\Delta_\tau^2|$ (diagnostic) & no temporal objective & $\mathcal{L}_\text{temp}$, guidance 1.0 & 3.72$\to$2.32 \\
5\,Hz stutter & landmark speed by frame phase & 30$\to$25\,fps frame drop & native 25\,fps & peak/trough 1.35$\to$1.12 \\
seam every 0.64\,s & landmark speed by chunk position & independent chunks & temporal co-denoising & chunk-start 2.77$\to$2.12 \\
jaw/cheek twitch & alignment-point jerk, jerk maps & rounded per-frame alignment & smoothed alignment & 2.0$\to$0.2\,px \\
not expressive & motion range vs a real speaker & calmed brows, small head motion & gains, sway & head range $\times$2.1 \\
``smudge blob'' mouth & close-ups; Table~\ref{tab:quality} & dark lighting; no rec.\ term & presentation light, $\mathcal{L}_\text{rec}$ & Fig.~\ref{fig:mouth}; Table~\ref{tab:quality} \\
\bottomrule
\end{tabular}}
\caption{Defects reported by the human viewer, their measurement and fix. Figures from different lighting set-ups are not comparable with each other.}
\label{tab:fixes}
\end{table}

\paragraph{Standard quality metrics.}
Table~\ref{tab:quality} reports, against the plain render:
\begin{itemize}
\item SyncNet LSE-C/LSE-D and audio--video offset~\cite{chung2016syncnet,prajwal2020wav2lip};
\item ArcFace~\cite{deng2019arcface} identity similarity;
\item lower-face colour shift (CIELAB $\Delta E$);
\item a detail ratio (Laplacian variance relative to the render);
\item flow-compensated warping error~\cite{lai2018blind} with RAFT flow~\cite{teed2020raft} computed on the render, so real motion is not counted.
\end{itemize}
On test set 5, the fine-tunes with the reconstruction term (E2, S1) keep identity at 0.986--0.987 and shift lower-face colour by $\Delta E \approx 2.8$--$2.9$, as little as stock LatentSync (0.983, 2.89).
Run D drifts (0.964, 5.91).
Every neural system keeps only 0.42--0.55 of the render's detail, so the mouth stays softer than the render even after the fix.
Warp excess (the temporal error beyond the render's own 1.60 grey levels) is 0.19--0.26 for the fine-tunes with $\mathcal{L}_\text{temp}$, 0.30 for run D and 0.54 for stock LatentSync.
SyncNet disagrees with both readers: it ranks stock LatentSync first (LSE-C 8.35) and the lip-read fine-tunes at about 6.4--6.8.
Only S0, which neither reader can read, scores lowest (5.95).
All offsets are within one frame.
This is why SyncNet confidence alone is not used to judge articulation.

\begin{table}[t]
\centering\small
\resizebox{\linewidth}{!}{%
\begin{tabular}{@{}lccccccc@{}}
\toprule
System & LSE-C $\uparrow$ & LSE-D $\downarrow$ & offset & identity $\uparrow$ & $\Delta E$ $\downarrow$ & detail & warp excess $\downarrow$\\
\midrule
stock LatentSync & 8.35 & 6.09 & +0.0 & 0.983 & 2.89 & 0.49 & +0.54 \\
run D & 7.45 & 6.30 & +0.0 & 0.964 & 5.91 & 0.42 & +0.30 \\
S0 (no lip reader) & 5.95 & 7.91 & -0.9 & 0.989 & 2.74 & 0.53 & +0.19 \\
S1 & 6.45 & 7.46 & -0.9 & 0.986 & 2.95 & 0.51 & +0.21 \\
NR (no rec.\ term) & 6.81 & 7.08 & -0.0 & 0.977 & 3.41 & 0.48 & +0.26 \\
\textbf{final: run E2} & 6.45 & 7.52 & -0.5 & 0.987 & 2.84 & 0.55 & +0.22 \\
\bottomrule
\end{tabular}}
\caption{Standard metrics on test set 5 (60 lines) (presentation lighting; means over clips). Identity, $\Delta E$, detail and warp excess are relative to the plain render (identity 1, $\Delta E$ 0, detail 1, warp excess 0).}
\label{tab:quality}
\end{table}

\section{Engine-side preliminary study}
\label{sec:engine}
Before any neural pass, we tuned the engine on a licensed MetaHuman.
Each round changed one thing and compared it paired against the current best (Table~\ref{tab:engine}).
Clean pixels (4 spatial samples per pixel, with articulation scaled by 0.85) and lighting that deepens the lip gap (no fill light, key light raised) helped.
Frontal light, phoneme-timed visemes, a brighter teeth texture and Audio2Face-3D through Epic's ARKit pose asset hurt.
The Audio2Face-3D result reflects that retargeting asset, not necessarily the model.

On test set 2, v14$\to$v39 is the lighting change alone (66\%$\to$48\% auto\_avsr; 77\%$\to$65\% AV-HuBERT).
The 45$^\circ$$\to$60$^\circ$ step on its own was within noise ($-0.07\pm0.08$).
About 45 variants were tuned on the same lines, so tuning-set effects are biased upward.

Measured with Face Mesh, the avatar's mouth interior was near black (interior-to-cheek brightness 0.12--0.34, against 0.79--0.86 for the real speaker), and the readers preferred it that way.
This is the bias that later produced the dark mouth, and the final system abandons that lighting (Section~\ref{sec:fixes}).
Hand-corrected lip shapes lost ($+0.51\pm0.20$), and a monocular motion-capture oracle was too lossy to bound anything (86\% vs 78\%).

\begin{table}[t]
\centering\small
\resizebox{\linewidth}{!}{%
\begin{tabular}{@{}lllll@{}}
\toprule
Variant & Change & Reference & $\Delta$NLL (auto\_avsr) & WER \\
\midrule
v14 & 4 samples/pixel, articulation $\times$0.85 & v00 (s1--s20) & $-0.23\pm0.15$ & 68\%$\to$59\% \\
v20/21 & frontal ``monitor'' light 0.3 / 0.6 & v14 & $+0.39\pm0.10$ / $+0.51\pm0.11$ & 78 / 79\% \\
v22 & phoneme-timed visemes (MFA~\cite{mcauliffe2017mfa}) & v14 & $+0.79\pm0.20$ & 84\% \\
v23/24 & Audio2Face-3D~\cite{nvidia2025a2f} via ARKit pose asset & v14 & $+1.31\pm0.21$ / $+1.29\pm0.22$ & 92 / 90\% \\
v27 & fill light $0.6\to0$ & v14 & $-0.14\pm0.06$ & 59\% \\
v31 & v27 + key raised to 45$^\circ$ & v14 & $-0.33\pm0.11$ & 57.5\% \\
v38 & v31 + brighter teeth texture & v31 & $+0.09\pm0.04$ & 62.5\% \\
\textbf{v39} & v31 + key at 60$^\circ$ & v14 & $\mathbf{-0.40\pm0.14}$ & \textbf{48.8\%} \\
\bottomrule
\end{tabular}}
\caption{Engine-side rounds on the licensed character (40 tuning lines unless stated; $\pm$2\,SE; negative is more readable).
Test set 2 (u1--u12, read once): v14$\to$v39, auto\_avsr 66\%$\to$48\% ($-0.34\pm0.24$), AV-HuBERT 77\%$\to$65\% ($-0.29\pm0.22$).}
\label{tab:engine}
\end{table}

\section{Discussion and conclusion}
\label{sec:conclusion}
\paragraph{Good teachers.}
A lip reader's loss on a one-step estimate turns a lip-sync model into one that a different reader, never in the loss, reads at well under half the plain render's word error on unseen sentences by other writers (78\%$\to$32\%).
A matched control without the lip reader barely moves.
The advantage does not shrink on unfamiliar text; in reader likelihood it grows.

\paragraph{Blind critics.}
The defects a viewer objected to cost the readers almost nothing at the size the viewer noticed: twitch, seams, stutter and a smudged interior.
Softening the mouth can even help the readers.
Each defect needed its own measurement and fix, and each was found by looking.

\paragraph{Lessons.}
For anyone using recognisers as rewards for generated faces:
\begin{enumerate}
\item Pair the reward with terms and fixes that encode what people see: here a temporal term, a reconstruction term, smoothed alignment and native frame rate.
\item Do not read a reader's indifference as quality.
\item Keep a human, ideally a blinded panel, in the evaluation loop.
\end{enumerate}

\paragraph{Open problems.}
The gap to the goal on hard lines (22\%/32\% on Harvard sentences), a human study, more identities and voices, and real-time inference.

\section{Reproducibility}
\label{sec:repro}

\paragraph{What exists.}
\begin{itemize}
\item \textbf{Scripts and per-run records.} The scripts are in the project's \texttt{research/} folder (\path{shared/lipread-loop/}, \path{1-neural-mouth/finetune/}, and \path{1-neural-mouth/finetune/drivers/} for the exact driver scripts). Training arguments and logs exist for runs A, C, D, E and S/NR; for run B only the driver script and checkpoints survive, and the pilot has no archived log.
\item \textbf{Code.} The code is not yet in a public repository; it is available on request.
\item \textbf{Data.} The character, the licensed engine assets and the TTS audio cannot be redistributed. To reproduce, build any MetaHuman Creator character you own and follow Appendix~\ref{app:recipe}.
\item \textbf{Variance.} Absolute WERs will differ with face, voice and lighting. Training variance is unmeasured: one seed per configuration, and checkpoint-to-checkpoint changes are large (E2's validation lip loss was 0.85 at step 250 and 0.54 at step 500).
\end{itemize}

\begin{table}[t]
\centering\small
\begin{tabular}{@{}lp{0.74\linewidth}@{}}
\toprule
Item & Setting \\
\midrule
Camera & \texttt{Stage\_ContactCam}, 1920$\times$1080, auto-exposure bias 1.5, vignette 0.15 \\
Movie Render Queue & 4 spatial, 1 temporal sample; 32 engine and 32 render warm-up frames; PNG \\
Frame rate & 25\,fps native (from test set 4 on); earlier, 30\,fps converted to 25\,fps by frame dropping \\
Reader-tuned light (v39) & key 3.5 at 60$^\circ$ elevation, $-36.9^\circ$ azimuth, 168\,cm, 120\,cm square source; no fill; rim 1.0; sky 0.05 \\
Presentation light & key 4.5 at 35$^\circ$ (same azimuth and distance); fill 0.6; rim 1.0; sky 0.05 \\
Light units & Unreal defaults for each light type (rect light: candela; values are relative across set-ups) \\
Encoding & renders H.264 crf 16 yuv420p; LatentSync output H.264 crf 18 (re-encoded once more at crf 18 on input) \\
Performance (final) & brows 1.0, eyes 0.9, smile 0.08, cheeks 0.3, asym 1, glances 2, mouth/jaw gain 0.85, head gain 2.0, sway 0.5 \\
Voice & \texttt{fal-ai/elevenlabs/tts/eleven-v3}, voice Jessica, stability 0.5, no seed (audio not bit-reproducible) \\
Flicker crops & mouth $(770,520,360,220)$, eyes $(820,400,280,100)$ in pixels of the 1080p frame (Tess only) \\
\bottomrule
\end{tabular}
\caption{Render, lighting and encoding settings.}
\label{tab:render}
\end{table}

\begin{table}[t]
\centering\small
\begin{tabular}{@{}lp{0.74\linewidth}@{}}
\toprule
Environment & Versions \\
\midrule
Unreal & UE 5.8.4 (Linux binary), MetaHuman Creator, Audio Driven Animation, Python Editor Script Plugin (remote execution) \\
LatentSync venv & Python 3.10, torch 2.5.1+cu121, LatentSync a229c39~\cite{latentsynccode}, InsightFace 0.7.3, onnxruntime-gpu 1.21.0, \\
 & mediapipe 0.10.11, DeepCache 0.1.1, lpips 0.1.4; weights \texttt{ByteDance/LatentSync-1.6}, \texttt{stabilityai/sd-vae-ft-mse} \\
auto\_avsr venv & system torch 2.7+cu128, mediapipe 0.10.21; auto\_avsr commit 182b628, beam 40 \\
AV-HuBERT venv & Python 3.9, torch 1.13.1+cu117, fairseq (pinned submodule), av\_hubert 258fb50, beam 50 \\
Rented machines & image \texttt{pytorch/pytorch:2.5.1-cuda12.1-cudnn9-devel}, 80\,GB disk, A100 80\,GB or H100 SXM \\
Local & RTX 4090 (24\,GB) and RTX A4000 (16\,GB) \\
\bottomrule
\end{tabular}
\caption{Software environments.}
\label{tab:env}
\end{table}

\paragraph{Compute.}
Rented GPU time (Vast.ai, A100 80\,GB and H100 SXM) cost \$73.34 in total, of which \$20.83 went to the control runs S1, S0 and NR and their validation renders. Test-set-5 renders and all reading ran on the local GPUs.
Runs A, C and D took 3.6, 2.4 and 1.7\,h on an A100, and runs E1 and E2 1.9\,h each on an H100.
Rendering the 226 f-lines took 3.1\,h on the 4090.
Final-settings inference takes about 2 minutes per 6-second clip on the 4090, about 20$\times$ slower than real time, and the alignment smoothing is non-causal.
The system is therefore offline-only as it stands.

\section{Limitations and ethics}
\label{sec:ethics}
\begin{itemize}
\item \textbf{No human study.} Every perceptual judgement here comes from one non-blind viewer plus our metrics; Appendix~\ref{app:study} proposes the study a stronger claim needs. The title's ``blind critics'' claim rests on Section~\ref{sec:blind}; ``good teachers'' on Section~\ref{sec:readability}.
\item \textbf{Scope.} One character, one synthetic voice, a near-frontal camera, short lines and 12--60-line test sets. The final model was retrained when the lighting changed; cross-lighting and cross-character behaviour are untested.
\item \textbf{Readers.} Both readers share LRS3-family training data and a cropping recipe, and agree in their biases (Section~\ref{sec:blind}).
\item \textbf{Licences.}
\begin{itemize}
\item LatentSync's weights are OpenRAIL++, so its use restrictions carry over to our fine-tuned weights.
\item AV-HuBERT, InsightFace's models and LRS3 are research-only or non-commercial; a product needs replacements.
\item Voice output follows ElevenLabs' terms, and MetaHuman outputs follow Epic's EULA.
\end{itemize}
\item \textbf{Ethics.}
\begin{itemize}
\item \textbf{Scope of use.} The method makes synthetic speech video more convincing. We applied it only to a character we own.
\item \textbf{Real-speaker footage.} The real speaker's public-domain footage was used to calibrate the readers and, separately, redrawn by stock LatentSync with his own audio as a reconstruction test. We never made anyone say words they did not say, and none of that footage is shown.
\item \textbf{Release.} If weights are released, they will be the character-specific weights only, under the OpenRAIL++ terms plus a prohibition on use with real people's likeness.
\item \textbf{Disclosure.} Outputs shown to people should be disclosed as synthetic and carry provenance metadata (for example C2PA).
\end{itemize}
\end{itemize}

\section*{Acknowledgments and use of AI tools}
Most of the engineering in this project (writing and running the code, the experiments and the analyses) and the drafting of this paper were done by an AI coding agent, Claude (Anthropic), working under the author's direction.
Earlier drafts were critiqued by independent AI reviewer agents; the experiments added in response (S1, S0, NR and the perturbation study) are reported here.
The author set the goals and directions, is the viewer of Section~\ref{sec:blind}, and takes full responsibility for the content.

\bibliographystyle{plainnat}
\bibliography{refs}

\appendix\sloppy
\section{Reproduction recipe}
\label{app:recipe}
Paths are relative to the project's \texttt{research/} folder (code available on request, Section~\ref{sec:repro}).
Every command below is the one used in this paper, copied from the driver scripts in \texttt{1-neural-mouth/finetune/drivers/}, with folder names updated to the project's current layout.
Each script's docstring documents its options.

\paragraph{0. Environments and assets.}
\begin{itemize}
\item Create the three virtual environments of Table~\ref{tab:env}: LatentSync's \texttt{.venv} from its \texttt{requirements.txt}; the lip-reading \texttt{.venv}; and \texttt{.venv\_avhubert} (see \texttt{shared/lipread-loop/README.md}).
\item Download the LatentSync~1.6 checkpoints, InsightFace \texttt{buffalo\_l}, the auto\_avsr VSR checkpoint and the AV-HuBERT checkpoint \texttt{self\_large\-\_vox\_433h}.
\item Build an owned MetaHuman Creator character, place it on a stage level, calibrate the eyes (\texttt{shared/unreal-avatar/README.md}), and copy \texttt{shared/unreal-avatar/unreal-project/Scripts} into the UE project.
\item \texttt{align\_text.py} expects a second GPU (\texttt{cuda:1}); edit it on a single-GPU machine.
\end{itemize}

\paragraph{1. Lines and voices.} Add lines to \texttt{shared/lipread-loop/scripts.json}, then run, from the workspace root:
\begin{lstlisting}
set -a; . ./.env; set +a          # FAL_API_KEY for ElevenLabs via fal.ai
cd research/shared/lipread-loop && python3 voices.py
\end{lstlisting}

\paragraph{2. Render.} Start the Unreal editor, which takes about a minute to accept remote Python, and never run two \texttt{gen.py} at once.
\begin{lstlisting}
python3 gen.py runs/b1/variant.json --split dev                # presentation light (Table: render)
python3 gen.py runs/b1/variant.json --split train --only s21,...,s40
mkdir runs/b1ft && cp runs/b1/variant.json runs/b1ft/ && python3 gen.py runs/b1ft/variant.json --split ft
# runs B-D used runs/tft (v39 light, calm performance, 30 fps): the same with that variant.json
\end{lstlisting}

\paragraph{3. Training data.} Align and crop the f-line renders, starting in \texttt{shared/lipread-loop/}:
\begin{lstlisting}
cd ../../1-neural-mouth/LatentSync
ALIGN_SIGMA=2 CUDA_VISIBLE_DEVICES=0 .venv/bin/python ../finetune/prep_align.py \
   ../../shared/lipread-loop/runs/b1ft ../finetune/data_b1 $(echo f{1..226})
cd ../finetune && ../../shared/lipread-loop/.venv/bin/python prep_roi.py \
   data_b1 $(echo f{1..226})
# runs B-D: data/ from runs/tft without ALIGN_SIGMA
\end{lstlisting}

\paragraph{4. Train on a rented 80\,GB GPU.} \texttt{bootstrap.sh} uploads the code, the data, the readers and the models, then installs the packages.
\begin{lstlisting}
DATA=data_b1 EVALSET=<dir with video/, audio/> ./bootstrap.sh <instance>
./vast.sh <instance> ssh "mkdir -p runs/ftD"; rsync runs_remote/ftD/step_500.pt root@<ip>:/workspace/ft/runs/ftD/
./vast.sh <instance> ssh "cd LatentSync && python ../finetune/ft_lipread.py --data ../finetune/data_b1 \
  --avsr ../third_party/auto_avsr --avsr_ckpt ../third_party/weights/vsr_trlrs2lrs3vox2avsp_base.pth \
  --train $(echo f{1..216}|tr ' ' ,) --val $(echo f{217..226}|tr ' ' ,) --init ../runs/ftD/step_500.pt \
  --lip_w 0.05 --reg_w 3 --temp_w 5 --rec_w 0.6 --rec_tmax 600 --steps 1000 --save_every 250 --val_every 250 \
  --out ../runs/ftE2"
./vast.sh <instance> down runs/ftE2/step_500.pt runs_remote/ftE2/
# run B: --data ../finetune/data, no --init, --steps 2000 (lip_w 0.05, reg_w 1)
# run D: --data ../finetune/data --init ../runs/ftB/step_2000.pt --reg_w 3 --temp_w 5 --steps 750
# S1/S0/NR: drivers/launch_ablation.sh (flags in Table: runs)
\end{lstlisting}

\paragraph{5. Inference.} Run from \texttt{LatentSync/}; the trained tensors are merged into the stock UNet on load.
\texttt{OUT\_DIR} must be \texttt{shared/lipread-loop/runs/<id>}, the audio folder must hold \texttt{lr\_<id>.wav}, and \texttt{refs.json} is copied in from the source run.
\texttt{ALIGN\_SIGMA} takes effect only together with \texttt{OVERLAP}.
\begin{lstlisting}
ALIGN_SIGMA=2 OVERLAP=8 GUIDE=1.0 .venv/bin/python ../finetune/infer_many.py \
  checkpoints/latentsync_unet.pt+../finetune/runs_remote/ftE2/step_500.pt \
  ../../shared/lipread-loop/runs/<id> ../../shared/lipread-loop/runs/b1 <UE project>/Saved/VO h1 h2 ...
\end{lstlisting}

\paragraph{6. Score.} Run from \texttt{shared/lipread-loop/}:
\begin{lstlisting}
python3 score.py runs/<id> dev; DEVICE=cuda:0 python3 score_avhubert.py runs/<id> dev
python3 readers.py <baseline> <id>; python3 wer_norm.py <ids> --split dev
python3 ../../1-neural-mouth/finetune/flicker.py <baseline> <id>      # re-place its crops for another character
cd ../../1-neural-mouth/LatentSync && .venv/bin/python ../finetune/quality_metrics.py --runs <ids> --ref b1 --ids ...
python3 ../finetune/perturb.py <id> <dev ids>                     # then score the pert_* runs as above
# test sets: once, at the end, with --final
\end{lstlisting}

\paragraph{Key code (abridged).}
Smoothed alignment (\texttt{infer\_many.py}, \texttt{prep\_align.py}):
\begin{lstlisting}[language=Python]
pts = [[lm[[43,48,49,51,50]].mean(0), lm[101:106].mean(0), lm[[74,77,83,86]].mean(0)]
       for lm in (face_detector(f)[1] for f in frames)]   # averaged points, not re-rounded
pts = gaussian_filter1d(np.array(pts), sigma=2, axis=0, mode="nearest")
faces = [restorer.align_warp_face(f, landmarks3=p, smooth=False) for f, p in zip(frames, pts)]
\end{lstlisting}
Temporal co-denoising (\texttt{infer\_many.py:overlap\_call}):
\begin{lstlisting}[language=Python]
for t in scheduler.timesteps:
    acc, wsum = zeros_like(lat), zeros(n_frames)
    for s, e, cond, w in windows:                       # 16 frames, stride 8, linear ramps
        eps = unet(cat([lat[:, :, s:e], *cond]), t, audio[s:e])
        acc[:, :, s:e] += eps * w; wsum[s:e] += w
    lat = scheduler.step(acc / wsum, t, lat).prev_sample
\end{lstlisting}
Temporal and reconstruction terms (\texttt{ft\_lipread.py:step\_loss}):
\begin{lstlisting}[language=Python]
d2 = lambda v: (v[:, 2:] - 2 * v[:, 1:-1] + v[:, :-2]).abs()
on = (t < 500).float()
temp = (relu(d2(gen_lower) - d2(render_lower)).mean((1,2,3,4)) * on).sum() / on.sum().clamp(min=1)
gm, rm = mouth_rgb(gen_face[::4], roi[::4]), mouth_rgb(render_face[::4], roi[::4])   # 128 px crops
rec = weighted_mean((gm - rm).abs().mean((1,2,3)) + lpips_alex(gm, rm).flatten(), t_frame < 600)
\end{lstlisting}

\section{Proposed human study}
\label{app:study}
Three experiments, to be pre-registered before data collection, comparing the plain render, stock LatentSync, run D and the final system on test-set lines:
\begin{enumerate}
\item \textbf{Paired preference.} 2AFC for realism and for visible artifacts; $N\ge40$ online participants with attention checks, about 30 trials each. Analysis: mixed-effects logistic regression with random intercepts for participant and clip, and Bradley--Terry scores.
\item \textbf{Audiovisual intelligibility.} Speech in babble at about $-6$\,dB SNR, plus an audio-only control (Sumby--Pollack paradigm~\cite{sumby1954visual}); $N\approx36$; Latin square so each sentence is heard once per listener. Analysis: keyword accuracy in a GLMM, and the visual benefit $R_a=(AV-A)/(1-A)$.
\item \textbf{Glitch detection.} A key press whenever a glitch is seen, at full and half speed; $N\ge20$. This tests whether the defects of Section~\ref{sec:fixes} are visible, and whether the fixes removed them.
\end{enumerate}

\section{Test-set lines}
\label{app:lines}
\small
\textbf{Test set 4 (y1--y12).}
\begin{enumerate}
\item The kettle clicked off twice before I remembered I'd already made tea.
\item My sister still owes me forty dollars from the wedding, and she knows it.
\item Halfway through the movie I realised I'd seen it before, years ago.
\item The upstairs neighbours vacuum at midnight, every single Sunday.
\item I found a receipt in my coat from a restaurant I don't remember.
\item We lost the dog for a while, and he was under the porch the whole time.
\item I keep meaning to call my grandmother back, then suddenly it's ten at night.
\item The bakery near work closed, so now my mornings feel kind of pointless.
\item I burned the rice again because I was arguing with someone online.
\item My knee aches when it rains, which here means most of the year.
\item My nephew taught me a card game and then beat me nine times.
\item Nobody told me the meeting moved, so I sat in an empty room for twenty minutes.
\end{enumerate}
\textbf{Test set 5 (z1--z60):} Harvard sentences, lists 1--6~\cite{harvard1969}, in order. The TTS service refused one sentence; before any rendering, z45 was replaced by list 7, sentence 1 (``We talked of the side show in the circus'').
\normalsize

\section{Example reads}
\label{app:examples}
\begin{table}[h]\centering\footnotesize
\begin{tabular}{@{}p{0.95\linewidth}@{}}
\toprule
\textsc{z1}\quad script: the birch canoe slid on the smooth planks\\
\quad plain render, auto\_avsr (88\%): \textbf{pushing} \textbf{you} \textbf{into} \textbf{a} \textbf{dark} smooth \textbf{place}\\
\quad plain render, AV-HuBERT (100\%): \textbf{they're} \textbf{watching} \textbf{you} \textbf{seek} \textbf{other} \textbf{small} \textbf{plays}\\
\quad final system, auto\_avsr (62\%): the \textbf{bush} \textbf{can} \textbf{no} \textbf{slit} on the smooth \textbf{plates}\\
\quad final system, AV-HuBERT (50\%): the \textbf{pushing} \textbf{news} \textbf{lead} on the smooth \textbf{plate}\\
\midrule
\textsc{z11}\quad script: the boy was there when the sun rose\\
\quad plain render, auto\_avsr (50\%): \textbf{in} the \textbf{morning} was \textbf{now} \textbf{where} the sun rose\\
\quad plain render, AV-HuBERT (38\%): the \textbf{roy} was \textbf{now} \textbf{on} the sun rose\\
\quad final system, auto\_avsr (0\%): the boy was there when the sun rose\\
\quad final system, AV-HuBERT (0\%): the boy was there when the sun rose\\
\midrule
\textsc{z21}\quad script: the small pup gnawed a hole in the sock\\
\quad plain render, auto\_avsr (89\%): \textbf{when} the small \textbf{power} \textbf{will} \textbf{not} \textbf{hold} \textbf{like} a \textbf{star}\\
\quad plain render, AV-HuBERT (67\%): in the small \textbf{palm} \textbf{with} \textbf{god} a hole in \textbf{his} \textbf{gun}\\
\quad final system, auto\_avsr (56\%): the small \textbf{pep} \textbf{got} a hole \textbf{inside}\\
\quad final system, AV-HuBERT (33\%): the small \textbf{pep} \textbf{got} a hole in the \textbf{sky}\\
\midrule
\textsc{z31}\quad script: hoist the load to your left shoulder\\
\quad plain render, auto\_avsr (43\%): \textbf{or} \textbf{slow} to your left shoulder\\
\quad plain render, AV-HuBERT (43\%): \textbf{or} \textbf{slowed} to your left shoulder\\
\quad final system, auto\_avsr (0\%): hoist the load to your left shoulder\\
\quad final system, AV-HuBERT (57\%): \textbf{or} \textbf{is} \textbf{it} \textbf{clothed} to your left shoulder\\
\midrule
\textsc{z41}\quad script: a king ruled the state in the early days\\
\quad plain render, auto\_avsr (67\%): \textbf{and} \textbf{84th} \textbf{instead} \textbf{of} the early days\\
\quad plain render, AV-HuBERT (89\%): \textbf{and} \textbf{i} \textbf{have} \textbf{heard} \textbf{this} \textbf{saying} \textbf{nearly} days\\
\quad final system, auto\_avsr (44\%): \textbf{i} \textbf{can't} \textbf{roll} the \textbf{stand} in the early days\\
\quad final system, AV-HuBERT (67\%): \textbf{i} \textbf{gained} \textbf{for} \textbf{all} \textbf{this} \textbf{sand} in the early days\\
\midrule
\textsc{z51}\quad script: the frosty air passed through the coat\\
\quad plain render, auto\_avsr (71\%): \textbf{foster} \textbf{care} \textbf{rides} through the \textbf{coast}\\
\quad plain render, AV-HuBERT (71\%): \textbf{fuzzy} \textbf{hair} \textbf{rats} \textbf{on} the coat\\
\quad final system, auto\_avsr (0\%): the frosty air passed through the coat\\
\quad final system, AV-HuBERT (29\%): the \textbf{fossy} air passed through the \textbf{code}\\
\bottomrule
\end{tabular}
\caption{Both readers' reads of the first sentence of each Harvard list in test set 5 (a fixed rule, not a selection), for the plain render and the final system; words not in the script are in bold, and the per-clip WER is in parentheses. All reads are in \texttt{shared/lipread-loop/runs/<run>/\{auto\_avsr,avhubert\}.json}.}
\label{tab:examples}
\end{table}

\end{document}